\documentclass{article}

\usepackage[T1]{fontenc}
\usepackage{microtype,graphicx,booktabs,amsmath,amssymb}
\graphicspath{{fig/}}
\usepackage[hyperfootnotes=false]{hyperref}

\usepackage[preprint]{icml2027}

\usepackage{enumitem}
\usepackage{tabularx,colortbl}

\definecolor{spsgray}{gray}{0.92}
\newcolumntype{R}{>{\raggedleft\arraybackslash}X}
\newcommand{\studytable}{\small\renewcommand{\arraystretch}{1.12}\setlength{\tabcolsep}{4pt}}

\hypersetup{
    pdftitle={How Should We Loop a Video Diffusion Transformer?},
    pdfauthor={Haomin Zuo, Qiyang Zhou, Li Shen}
}

\icmltitlerunning{How Should We Loop a Video Diffusion Transformer?}

\newcommand{\method}{Second-Pass Scaling}

\newcommand{\norm}[1]{\left\lVert #1 \right\rVert}

\begin{document}

\makeatletter
\@clubpenalty=10000
\makeatother

\clubpenalty=10000
\widowpenalty=10000
\displaywidowpenalty=10000

\twocolumn[
    \icmltitle{How Should We Loop a Video Diffusion Transformer?}

\icmlsetsymbol{corresponding}{\textdagger}

\begin{icmlauthorlist}
    \icmlauthor{Haomin Zuo}{sysu}
    \icmlauthor{Qiyang Zhou}{sysu,slai}
    \icmlauthor{Li Shen}{sysu,slai,corresponding}
\end{icmlauthorlist}

\icmlaffiliation{sysu}{Sun Yat-sen University, Shenzhen, China}
\icmlaffiliation{slai}{Shenzhen Loop Area Institution, Shenzhen, China}

\icmlcorrespondingauthor{Lishen}{shenli6@mail.sysu.edu.cn}

    \vskip 0.3in
]

\printAffiliationsAndNotice{}

\begin{abstract}
A video diffusion transformer can spend its computation revisiting a noisy clip within a denoising step or taking more steps at progressively lower noise levels. Reusing blocks makes the first option attractive under a parameter budget, but when should each block revisit the video, and what does it contribute on its return? We test three ways to visit six blocks twice and find that the best order depends on the objective. Immediate reuse best preserves the input image, two intervening calls maximize text-to-video caption alignment, and a full second pass minimizes image-to-video denoising error. The second pass preserves appearance through frame-specific corrections whose benefit nearly vanishes when we shift them across frames. Supervising the first pass improves image fidelity with shared weights but reduces it with independent copies. After joint training, the first pass dominates the gradient from text features that vary jointly across space and time. We introduce Second-Pass Scaling (SPS), which retains the joint gradient direction for these features and takes its norm from the second pass. At 954M parameters, SPS improves on ordinary two-exit training by 2.2 points on VBench and 1.4 on VBench-I2V without changing inference.
\end{abstract}

\section{Introduction}
When a blue jay lifts its wing, the dark band on its feathers should move with the wing while the grain of the wooden feeder stays in place. A generator that copies the first frame preserves both textures perfectly and misses the action. To preserve the bird as it moves, a video diffusion transformer (DiT) must decide where each detail belongs in each frame.

A video DiT can revisit that decision in two ways. At the next sampling step, it sees a new version of the clip at a lower noise level. Within a step, it can apply the same transformer blocks again. In this \emph{looped} denoiser, the noisy input stays fixed while attention mixes information across frames. A block that first encounters a patch of blue feathers can revisit it with information about the wing's position in neighboring frames.

Reusing a block adds depth without adding weights, but what the block sees on its return depends on when it runs. An immediate repeat lets it refine its own output, while a longer gap lets other blocks mix information across frames first. Which order best preserves the bird as it moves? At a fixed budget, each repeat leaves fewer calls for sampling. Yet a finer sampler could follow the denoiser more closely and still place the band where the wing was a frame earlier. Can a second pass correct such errors?

\begin{figure}[t]
\centering\includegraphics[width=\columnwidth]{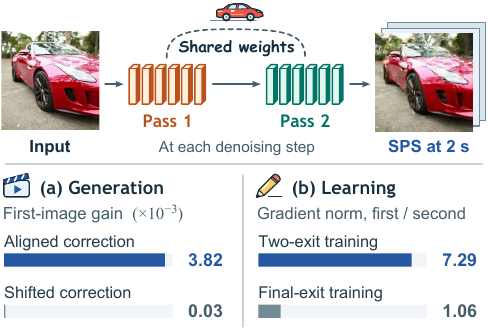}
\caption{Two roles of a shared block. (a) Shifting corrections across frames nearly removes the second pass's gain in image fidelity. (b) After two-exit training, the first pass dominates the local text gradient even when we measure only the final loss. Loop-SPS generated the frame on the right.}
\label{fig:overview}
\vspace{-0.4cm}
\end{figure}

We first separate the cost of storing weights from the cost of using them. Sharing allows wider blocks at a fixed parameter count, but each repeat replaces a distinct transformation at fixed depth. Among four allocations of twelve core calls, six blocks visited twice lead on both caption and image alignment. At 134M parameters this loop outperforms a narrower dense model on both measures.

Reordering the same twelve calls reveals a trade-off between denoising and generation. Immediate reuse best preserves the input image, two intervening blocks give the highest caption margin, and five minimize image-to-video denoising error. Selecting a loop by denoising error alone would miss both alignment optima on generated videos.

To isolate what a return visit adds, we run the same six blocks twice and use an exit after each pass to compare predictions for the same noisy video at a fixed noise level. The deeper prediction preserves the input image better than the shallow one even when we give the latter more sampling steps at equal cost in block calls. Shifting the second pass's correction across frames preserves its magnitude and temporal mean, yet removes almost its entire gain over the first exit (Figure~\ref{fig:overview}a). Preserving a \emph{still} image depends on applying the right correction to each \emph{moving} frame.

The first exit also lets us supervise the loop halfway through. This extra loss improves image fidelity at the final exit when the passes share weights, but reduces it with identically initialized independent copies. Even the final loss alone reaches each shared block twice. How much does each visit contribute to the shared update?

We trace the final loss through a shared text projection, isolating the text features that vary jointly across patches and frames, as the band on the wing would. After two-exit training, the first pass contributes a gradient 7.29 times as large as the second's for these features (Figure~\ref{fig:overview}b). Yet the first pass also aligns better with gradients from other clips in 29 of 32 comparisons. Discarding it would remove the more consistent of the two directions.

The second pass offers a different advantage. Since only the final loss reaches the second visit, its gradient norm excludes any direct contribution from the shallow loss. We introduce \method{} (SPS), which uses this norm to scale the combined local gradient while retaining its direction. At 954M parameters, the ordinary loop already outperforms an equally sized dense model on VBench and VBench-I2V. SPS improves both scores further.

Our study makes three contributions.
\begin{itemize}[leftmargin=1.25em,labelsep=.48em,topsep=2pt,itemsep=2pt,parsep=0pt]
\item \textbf{Loop design.} We separate the effects of parameter allocation, visit order and sampling budget. The preferred order depends on the generation objective, and extra sampling steps do not recover the image fidelity of a second pass at equal cost in block calls.
\item \textbf{Mechanism.} We isolate frame-specific corrections and show that sharing reverses the effect of shallow supervision. We trace first-pass dominance from text features to the optimizer update.
\item \textbf{Training.} SPS uses the second visit to set the local gradient norm. It improves both video benchmarks over ordinary training and a fitted schedule at 954M parameters without changing inference.
\end{itemize}

\section{Related Work}
\paragraph{Weight sharing across depth.}
Recurrent transformers reuse a transition or groups of layers \citep{universal,albert,brt}. In language models, reuse changes layer specialization, token routing and parallel decoding \citep{howloop,mor,rdparallel}. Architecture rankings also depend on which resources are fixed \citep{smelt}. Video diffusion adds a choice between depth within a step and the number of steps taken by the sampler.
\vspace{-0.1cm}
\paragraph{Recurrent diffusion models.}
Looped-DiT studies intermediate supervision and sampling in image synthesis \citep{loopdit}. ELT distills later predictions into earlier exits and includes class-conditional video experiments \citep{elt}. Other work distills pretrained denoisers \citep{distillloop} or routes tokens through experts \citep{dylomo}. We fix capacity, vary visit order and use a common target to isolate each pass's contribution.
\vspace{-0.1cm}
\paragraph{Video generation and supervision.}
Latent diffusion and diffusion transformers \citep{ldm,dit} extend to video by mixing information across frames \citep{videodiff,svd,latte,cog,wan}. Video models can vary the number of tokens \citep{flexvid}, restrict attention \citep{tilevid} or guide sampling with past frames \citep{histvid}. Separating appearance and dynamics matters for evaluation and motion attribution \citep{vbench,motive}. We use this distinction to study intermediate supervision \citep{deepsup}. Gradient balancing methods address competing tasks \citep{gradnorm,pcgrad,cagrad}. In a loop, the paths of a single loss can also compete at the same weight.

\section{Studying Loops in Video Diffusion}
\label{sec:setup}

\begin{table*}[t]
\caption{Six blocks visited twice lead the looped models on all six measures. All models make 16 calls and train on the final loss. T and I denote T2V and I2V. Q4 is the most active quartile of real clips. Bold marks the best value and underlining the runner-up.}
\label{tab:layouts}
\centering\studytable
\begin{tabular*}{\linewidth}{@{\extracolsep{\fill}}lrrrrrrr@{}}
\toprule
& & \multicolumn{2}{c}{Velocity MSE $\downarrow$} & \multicolumn{2}{c}{Alignment $\uparrow$} & \multicolumn{2}{c}{Activity error $\downarrow$}\\
\cmidrule(lr){3-4}\cmidrule(lr){5-6}\cmidrule(l){7-8}
Core allocation & Params (M) & T2V & I2V & T caption & I first image & T all & I Q4\\
\midrule
2 blocks, 6 visits & 81.99 & 0.5183 & 0.4477 & 0.0337 & 0.6428 & 10.53 & 6.85 \\
3 blocks, 4 visits & 94.99 & 0.5145 & 0.4420 & 0.0323 & 0.6492 & 10.40 & 6.79 \\
4 blocks, 3 visits & 107.98 & 0.5120 & 0.4387 & 0.0356 & 0.6409 & 9.16 & 6.73 \\
6 blocks, 2 visits & 133.96 & \underline{0.5089} & \underline{0.4337} & \underline{0.0387} & \underline{0.6535} & \underline{8.92} & \textbf{6.54} \\
\addlinespace[2pt]
Dense, narrow & 133.91 & 0.5165 & 0.4436 & 0.0326 & 0.6316 & 10.99 & 6.84 \\
Dense, same width & 211.92 & \textbf{0.5030} & \textbf{0.4258} & \textbf{0.0414} & \textbf{0.6682} & \textbf{8.13} & \underline{6.64} \\
\bottomrule
\end{tabular*}
\end{table*}

\subsection{Depth, Noise and Video Time}
We vary the depth of a denoising step and the number of sampling steps separately. This separates two ways of spending the same block budget and lets us test where a return visit changes the predicted video.

Let $z$ be a clean video latent, $\epsilon$ standard Gaussian noise of the same shape and $\sigma\in[0,1]$ the noise level. Flow matching \citep{fm,rectflow} defines the noisy input $x_\sigma$ and target velocity $u$,
\begin{equation}
 x_\sigma=(1-\sigma)z+\sigma\epsilon,\qquad u=\epsilon-z.
 \label{eq:flow}
\end{equation}
We predict all frames from a caption in text-to-video (T2V) generation. In image-to-video (I2V) generation, we also condition on a clean first latent frame and predict the rest.

\paragraph{Recurrent and dense models.}
We keep two input and two output blocks of Drishya Tiny \citep{drishya} distinct. Between them, $k$ blocks of width 768 run for $r$ passes, denoted $k\times r$. Each recurrent model stores $4+k$ blocks and executes $4+kr=16$. Each visit recomputes self-attention, text cross-attention and feed-forward features. Gradients flow through all visits.

We compare two dense models with 16 distinct blocks. Matching width fixes computation per prediction. Matching the parameter count of $6\times2$ narrows the dense model to 640 channels and lowers its cost from 94.20 to 57.72 GFLOPs.

\subsection{Training and Evaluation}
We train from scratch on 16,384 OpenVid-1M clips \citep{openvid}, each with 17 frames at $256\times256$. Each yields five latent frames with $8\times8$ patches and appears three times for T2V and once for I2V every four epochs. We match data order, noise and text dropout. We compare layouts and systems at the end of training and use an earlier checkpoint for controlled interventions.

\paragraph{Denoising and generation.}
We measure velocity mean squared error (MSE) on corrupted real clips at $\sigma\in\{.25,.50,.75,.95\}$. In free generation, models start from identical noise and follow their own predictions for 50 Euler steps with classifier-free guidance \citep{cfg} of 5 for T2V and 1 for I2V unless specified. A loop that minimizes error on a common input may rank differently once its predictions shape the rest of the sampling trajectory.

\paragraph{Alignment and activity.}
For T2V, we subtract each frame's mean CLIP cosine similarity \citep{clip} to 255 other captions from its similarity to the correct one. The \emph{caption margin} averages this difference over frames. For I2V, \emph{first-image similarity} averages DINO cosine similarity \citep{dino} between the input and each future frame. A static copy scores 1, so we also measure \emph{activity}, the mean absolute RGB change between adjacent future frames on a 0 to 255 scale. Both motion and flicker can raise it. Activity error is the absolute difference between generated and real activity per source. We report the most active quartile of real clips (Q4) separately. This fixes the group across models and isolates the cases where copying the input incurs the largest activity error.

\paragraph{Paired comparisons.}
We pair inputs and initial noise across models. Layout selection, the direction and scale ablation and the final comparison use separate sources. Intervals are paired 95\% bootstrap intervals over sources at fixed weights.

\section{Designing the Loop}
\label{sec:layout}

\paragraph{How much depth should be shared?}
Twelve core calls can run two blocks six times or six blocks twice. Across four allocations, both velocity errors fall as we use more distinct blocks (Table~\ref{tab:layouts}). The $6\times2$ loop leads the other loops on all six measures. At fixed width, repeated visits thus recover only part of the benefit of distinct weights.

Fixing storage changes the comparison. At 134M parameters, sharing allows 768 channels per block where the dense model fits 640. The loop gains .0061 in caption margin and .0219 in first-image similarity over the narrow dense model. At equal width, the dense model leads on both scores but stores 78M more parameters. Sharing trades distinct transformations for wider ones.

The $6\times2$ and $2\times6$ loops repeatedly trade places in image fidelity as both velocity errors fall. We therefore compare layouts at equal exposure.

\begin{figure}[t]
\centering\includegraphics[width=\columnwidth]{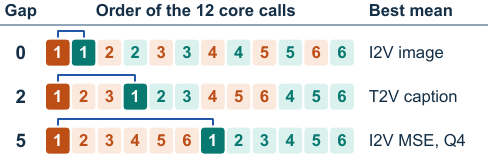}
\caption{Block numbers in execution order. Orange and green mark first and second visits. Brackets link calls to block 1.}
\label{fig:ribbons}
\vspace{-0.18cm}
\end{figure}

\paragraph{Spacing at fixed capacity.}
To isolate spacing from capacity, we reorder the same twelve calls (Figure~\ref{fig:ribbons}). The gap counts the intervening calls between visits to each block.

\begin{table}[t]
\caption{Spacing at fixed capacity. The lowest denoising error occurs at a longer gap than either alignment optimum.}
\label{tab:spacing}
\centering\studytable
\begin{tabular*}{\linewidth}{@{\extracolsep{\fill}}lrrrr@{}}\toprule
Gap & I MSE $\downarrow$ & T caption $\uparrow$ & I image $\uparrow$ & I Q4 $\downarrow$\\ \midrule
0 & .43611 & .03889 & \textbf{.65563} & 6.809\\
2 & .43490 & \textbf{.04043} & .65279 & 6.602\\
5 & \textbf{.4337} & .0387 & .6535 & \textbf{6.54}\\
\bottomrule\end{tabular*}
\end{table}

Longer gaps lower I2V denoising and Q4 activity errors (Table~\ref{tab:spacing}). Immediate reuse best preserves the input image, yet gives the largest activity error on active clips. Two intervening blocks maximize caption margin and lower Q4 error by .207 $[.019,.394]$ relative to immediate reuse.

We therefore select spacing by the intended generation objective. A gap of five also lets us isolate a return visit by comparing predictions before and after repeating the same sequence of blocks.

\section{What Does the Second Pass Add?}
\label{sec:field}

\paragraph{Isolating the second pass.}
Does a second pass simply do work that a finer sampler could do? We give the same loop two exits. The same output blocks and head read velocities $v_1$ and $v_2$ after passes one and two. The second pass receives the first pass's core features directly. We train with
\begin{equation}
 \mathcal L=(1-\lambda)\mathcal L_2+\lambda\mathcal L_1,\quad
 \mathcal L_j=\mathbb E\big[\mathrm{MSE}(v_j,u)\big],
 \label{eq:exits}
\end{equation}
where $j$ indexes the exit and we average over clips and noise. We set the shallow loss weight $\lambda$ to 0 for final-exit training and $1/2$ for two-exit training. The latter raises shallow first-image similarity from .3998 to .6410, slightly above the .6346 of a separately trained shallow model. We can now study the correction $\delta=v_2-v_1$ with a competitive shallow exit.

\begin{table}[t]
\caption{Spending depth within or across steps. Both exits use the same model and initial noise. A shallow step costs 10 block calls per guidance branch and a deep step costs 16. The last two rows match the call budget.}
\label{tab:budget}
\centering\studytable
\begin{tabular*}{\linewidth}{@{\extracolsep{\fill}}lrrrrr@{}}\toprule
Visits & Steps & Calls & I image $\uparrow$ & T error $\downarrow$ & I Q4 $\downarrow$\\ \midrule
1 & 31 & 310 & .64893 & 7.306 & 7.131\\
2 & 31 & 496 & .65296 & 6.574 & 7.118\\
1 & 50 & 500 & .64096 & 7.657 & 6.969\\
2 & 50 & 800 & .64478 & 6.867 & 6.929\\
1 & 80 & 800 & .63559 & 7.816 & 6.884\\\bottomrule
\end{tabular*}
\vspace{-0.2cm}
\end{table}

\begin{figure*}[t]
\centering\includegraphics[width=\textwidth]{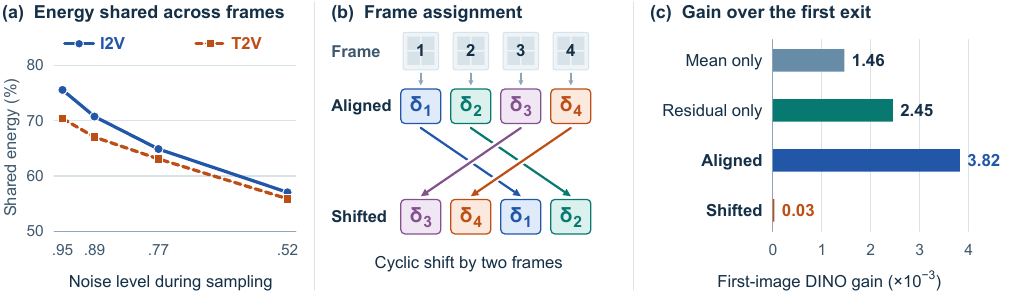}
\caption{Why frame assignment matters. (a) As noise falls, less of the correction is common to all frames. (b) At each step we shift the four I2V corrections $\delta_t$ by two latent frames, preserving their mean and norm. (c) Only .00003 of the .00382 gain in first-image similarity survives the shift. The bars show separate interventions relative to the first exit.}
\label{fig:time}
\end{figure*}

\paragraph{Depth versus sampling steps.}
At 800 calls per branch, 50 deep steps improve first-image similarity by .00919 over 80 shallow steps (Table~\ref{tab:budget}). Switching exits at 50 steps accounts for .00382. The rest arises because 30 extra shallow steps \emph{reduce} similarity. The same ranking holds at a smaller budget. Just 31 deep steps outperform 50 shallow steps by .01200. At both budgets depth also lowers T2V activity error, while finer sampling lowers I2V Q4 error. At 800 calls the two paths also take nearly identical time to sample a batch.

Why can more steps hurt? From 31 to 80 steps, the shallow sampler approaches its 320-step midpoint solution (RMS distance .0702 to .0273), yet image similarity falls on 25 of 32 trajectories. Doubling the midpoint step count from 160 to 320 shifts each endpoint by about .001 RMS in latent space. The two solutions remain .047 apart. Finer sampling follows the shallow field more closely without recovering the deep prediction. With pretrained Wan, 30 deep steps also outperform 50 shallow steps on DOVER at equal block cost in both runs.

When we spend depth matters too. Making the first 16 of 50 steps shallow raises T2V activity error by .640 $[.484,.801]$ relative to making the last 16 shallow.

\paragraph{What the shallow field misses.}
Changing an Euler step size moves along $v_1$. Taking two shallow half steps adds a second direction. The component of $\delta$ orthogonal to both accounts for 96.8\% to 99.2\% of its energy on I2V trajectories. In high dimensions even an unrelated direction could have a large residual. Adding just this component to $v_1$ on corrupted real clips recovers 72\% of the mean reduction in velocity MSE. The gain peaks at $\sigma=.25$ and its interval spans zero at $\sigma=.95$. Depth thus adds useful information outside these local sampling directions, particularly at low noise.

\paragraph{Does the timing of the correction matter?}
If the second pass restored the same detail in every frame, the temporal mean of $\delta$ would suffice. Yet the fraction of I2V correction energy shared across frames falls from 75.6\% to 57.1\% as $\sigma$ drops from .952 to .523. T2V shows a similar decline without a reference image (Figure~\ref{fig:time}a).

Adding only the temporal mean of $\delta$ raises first-image similarity from .64096 to .64242. Adding only the frame-specific residual gives .64341. Is temporal variation alone sufficient, or must each correction reach a particular frame?

We sample with $v_1+P\delta$, where $P$ shifts the correction by two of the four future latent frames (Figure~\ref{fig:time}b). The shift preserves the mean and norm of $\delta$ at each input. RGB activity barely changes (8.838 to 8.805), yet similarity falls from .64478 to .64099, near the shallow score and below that of the mean alone. Assigning residuals to the wrong frames can thus undo the gain from the shared correction (Figure~\ref{fig:time}c). The shift also lowers similarity in both models at the end of training.

\section{How Sharing Changes Learning}
\label{sec:backward}

\subsection{When Does Shallow Supervision Help?}
The shallow exit lets us see what the second pass adds. Its loss can also train the very blocks that make the correction. To test how much sharing matters, we give the second pass independent copies of the core blocks, preserving the initial predictions. We train each architecture with and without shallow supervision and evaluate the deep exit.

\begin{figure}[t]
\centering\includegraphics[width=\columnwidth]{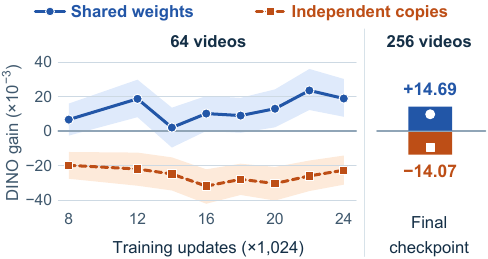}
\caption{Effect of shallow supervision on final-exit image fidelity. Each gain compares two-exit with final-exit training. Shading shows paired 95\% intervals. The reversal persists on the full development set at the end of training.}
\label{fig:supervision}
\vspace{-0.4cm}
\end{figure}

Sharing reverses the effect of shallow supervision (Figure~\ref{fig:supervision}). At the end of training, the shallow loss raises first-image similarity by .01469 with shared weights and lowers it by .01407 with independent copies. In both cases it changes the features passed forward. Only with sharing does it directly train the blocks that refine those features.

Could reduced motion explain this? At an earlier checkpoint, activity falls in both models, yet similarity moves in opposite directions. The reversal also persists when the two copies start from different initial weights.

Supervision also changes the value of feature reuse. Caching the first visit's image keys and values \emph{improves} similarity under final-exit training but \emph{hurts} under two-exit training. A fixed image can require a fresh representation on its return.

\paragraph{Tracing a shared update.}
A benefit from sharing need not mean that both visits shape the update equally. We trace their contributions at the output projection of text cross-attention, where caption information enters video patches on both visits. We use captioned T2V examples to isolate this path from image conditioning.

A fixed texture varies across patches. A global change in lighting varies across frames. A mark on a moving wing varies jointly across both. We isolate this last component by subtracting the separate spatial and temporal effects.

Let $X_{t,p}$ denote the feature vector entering the projection at latent time $t$ and patch $p$. We define
\begin{equation}
 M(X)_{t,p}=X_{t,p}-\bar X_{\cdot,p}-\bar X_{t,\cdot}+\bar X_{\cdot,\cdot}.
\label{eq:component}
\end{equation}

Each bar averages the dotted axes within a channel. This residual can include object motion, camera shifts and flicker. With tokens as rows, the projection with weight $W$ has linear output $Y=XW^\top$. For loss derivative $D$ with respect to $Y$, the weight gradient is $D^\top X$. We call the contribution $D^\top M(X)$ the \emph{local gradient}. At the early two-exit checkpoint, the local gradient norm is 14.65 times as large on the first visit as on the second.

\subsection{Why Does the First Pass Dominate?}
Can a smaller shallow loss balance the visits? Before weighting the losses, let $A$ denote the local gradient of the shallow loss through visit one. Let $B$ and $C$ denote the local gradients of the deep loss through visits one and two, respectively. Changing $\lambda$ rescales $B$ and $C$ equally. Only the first visit also receives $\lambda A$. Replaying both losses at one checkpoint lets us vary the weight of the shallow loss without changing the learned features.

At fixed weights, dividing both norms by the deep loss weight $1-\lambda$ gives the first-to-second norm ratio
\begin{equation}
 R(\lambda)=\frac{\norm{B+qA}_F}{\norm{C}_F},
 \qquad q=\frac{\lambda}{1-\lambda},
 \label{eq:bound}
\end{equation}
for $0\leq\lambda<1$ and $C\ne0$, where $\norm{\cdot}_F$ is the Frobenius norm. If $A$ and $B$ have positive inner product, the minimum occurs at $\lambda=0$.

\begin{figure}[t]
\centering\includegraphics[width=\columnwidth]{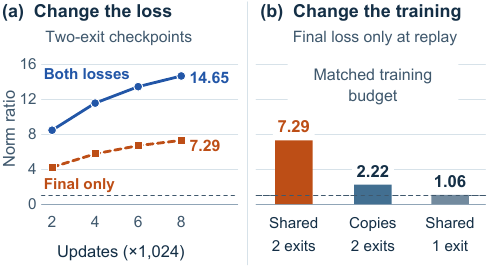}
\caption{First-to-second local gradient norm ratio. (a) Removing the shallow loss at fixed weights leaves a large imbalance. (b) With the same final-loss measurement, training only the final exit gives nearly equal norms. The dashed line marks parity.}
\label{fig:gradient}
\vspace{-0.2cm}
\end{figure}

The inner product is positive in every tested case. At this checkpoint, $A$ and $B$ are nearly parallel (cosine .991). Dropping the shallow loss at these weights reduces the ratio from 14.65 to 7.29 (Figure~\ref{fig:gradient}a). Training on the final loss from the start gives 1.06. Training both exits with independent copies gives 2.22 (Figure~\ref{fig:gradient}b). The imbalance thus reflects what shared blocks learn under joint supervision. It persists when only one loss reaches them.

Where does this imbalance enter $D^\top M(X)$? The norm ratio is 5.90 for the features $M(X)$ but only 1.23 for the derivatives $D$. On its second visit, attention assigns 82.3\% of its mass to the end-of-sequence token, up from 55.1\%. Exchanging just these probabilities between visits while preserving the other tokens' relative weights brings the feature ratio to 1.00. The two passes read the same caption, but the second distributes much less of its attention over individual words.

\paragraph{Influence on the optimizer.}
We replay AdamW with and without both local terms. The difference has 16.47\% of the full update norm across the six projections. Averaging each visit's marginal effect over both orders of addition and projecting onto this difference attributes 97.6\% of the local effect to the first visit, versus 48.9\% after final-exit training. The second visit refines individual frames, yet the first largely determines this part of the update.

\section{Second-Pass Scaling}
\label{sec:method}

\begin{figure*}[t]
\centering\includegraphics[width=\textwidth]{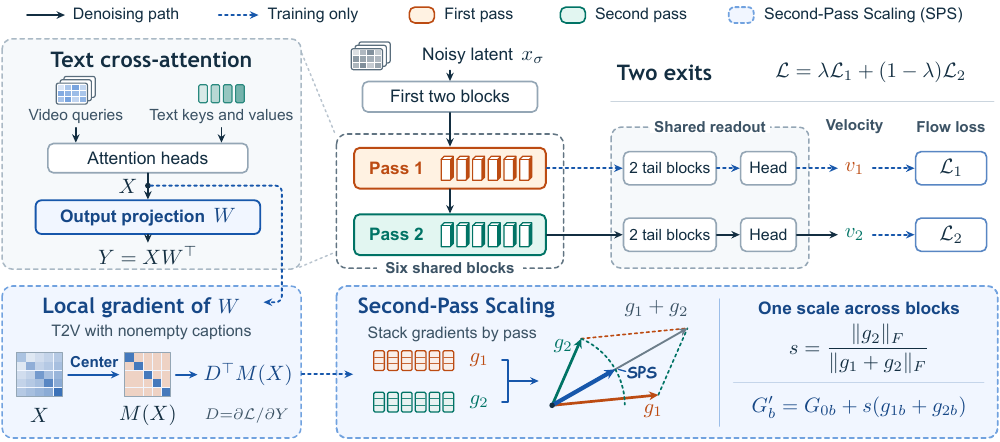}
\caption{Second-Pass Scaling at the shared text cross-attention projection. Both losses reach pass one. Only $\mathcal L_2$ reaches pass two. For captioned T2V examples, the blue arrow follows the joint local gradient and takes its length from the second pass.}
\label{fig:scaling}
\end{figure*}

\begin{table*}[t]
\centering
\caption{Generation under different training rules. A preset schedule recovers most of the caption gain over Loop. SPS further reduces activity error, especially in T2V and on the most active I2V clips (Q4). All three loops use identical inference.}
\label{tab:method}\studytable
\begin{tabularx}{\linewidth}{l*{5}{R}}\toprule
& \multicolumn{2}{c}{Alignment $\uparrow$} & \multicolumn{3}{c}{Activity error $\downarrow$}\\
\cmidrule(lr){2-3}\cmidrule(lr){4-6}
Denoiser & T caption & I first image & T all & I all & I Q4\\ \midrule
Dense, same width & .04171 & .67782 & 7.506 & 5.188 & \textbf{7.483}\\
Loop & .03622 & .67864 & 7.549 & 5.155 & 7.853\\
Scheduled Loop & .04179 & .68047 & 7.245 & 5.142 & 7.704\\
\rowcolor{spsgray}
\textbf{Loop-SPS} & \textbf{.04203} & \textbf{.68145} & \textbf{7.080} & \textbf{5.139} & 7.568\\
\bottomrule\end{tabularx}
\vspace{-0.2cm}
\end{table*}

\subsection{A Shared Direction and a Second-Pass Scale}
Even the smallest ratio attainable by changing loss weights at this checkpoint is 7.29 (Eq.~\ref{eq:bound}). Should we drop the first visit's local gradient? We compare each visit's gradient on one batch with the final-loss gradient on the remaining clips. The first visit aligns better in 29 of 32 comparisons across eight batches and four noise levels (mean cosine .0535 vs.\ .0265). To retain the more consistent signal, SPS keeps the joint direction. The second visit provides a natural scale for each batch because only the final loss contributes directly to its gradient norm.

\paragraph{Scaling the local gradient.}
For each shared block $b\in\{1,\ldots,6\}$, let $A_b$, $B_b$ and $C_b$ denote the three local gradients from Section~\ref{sec:backward} accumulated over a minibatch. The two visits contribute local gradients $g_{1b}$ and $g_{2b}$ to the shared projection. After loss weighting, these are
\begin{equation}
 g_{1b}=\lambda A_b+(1-\lambda)B_b,\quad
 g_{2b}=(1-\lambda)C_b.
 \label{eq:visits}
\end{equation}
Let $G_{0b}$ contain the complementary feature components and all gradients from I2V and empty captions. Ordinary training uses $G_{0b}+g_{1b}+g_{2b}$. Stack the six matrices for each visit $i\in\{1,2\}$ into $g_i=(g_{ib})_{b=1}^6$. SPS uses one factor $s$ to form the modified gradient $G'_b$ (Figure~\ref{fig:scaling}),
\begin{equation}
 s=\frac{\norm{g_2}_F}{\norm{g_1+g_2}_F},\quad
 G'_b=G_{0b}+s(g_{1b}+g_{2b}).
 \label{eq:scaling}
\end{equation}
We set $s=0$ if the denominator is at most $10^{-18}$. For $s>0$, the joint local gradient has norm $\norm{g_2}_F$. SPS preserves the ratio between visits and adjusts the strength of their joint local gradient relative to $G_{0b}$. We apply it before clipping and AdamW. At inference, Loop and Loop-SPS follow identical paths. Each prediction takes 16 block calls and a single readout after the second pass.

\begin{figure*}[t]
\centering\includegraphics[width=\textwidth]{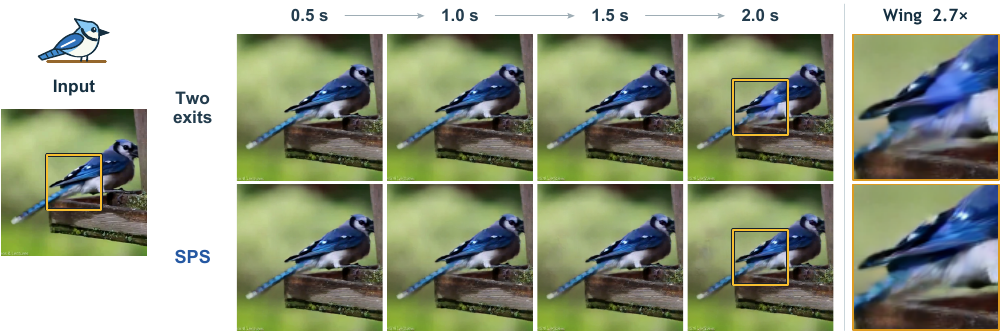}
\caption{Loop (two exits) and Loop-SPS share the input, caption and noise (Table~\ref{tab:method}). Both preserve the bird's pose. In the crops at two seconds, SPS retains a more distinct dark band on the wing.}
\label{fig:qualitative}
\end{figure*}
\paragraph{What does batchwise scaling add?}
Loop sums the two local gradients. Scheduled Loop applies four preset multipliers in succession. SPS computes one multiplier per batch. All three use the same two-exit loss.

The schedule recovers 96\% of the .00581 caption gain of SPS over Loop (Table~\ref{tab:method}). Batchwise scaling contributes more on active clips. SPS lowers T2V activity error by .165 and I2V Q4 error by .136 relative to the schedule. The latter accounts for nearly half the .285 Q4 reduction over Loop. Less active clips offset most of the gain, leaving a reduction of .003 across all I2V clips.

With 36.8\% fewer parameters, Loop-SPS slightly exceeds the same-width dense model on both alignment measures. The dense model retains a .085 advantage on Q4. Both alignment gains and the Q4 gain over Loop recur on the development set. Figure~\ref{fig:qualitative} compares the two loops on the blue jay.

\begin{table}[t]
\centering\studytable
\caption{Direction and norm at the early checkpoint. We choose each from the joint gradient (Sum) or the second visit (Second) and scale each block separately.}
\label{tab:directions}
\begin{tabular*}{\linewidth}{@{\extracolsep{\fill}}llrrr@{}}\toprule
Direction & Length & T caption $\uparrow$ & I image $\uparrow$ & I Q4 $\downarrow$\\\midrule
Sum & Sum & .02935 & .65151 & 7.954\\
Sum & Second & .03354 & .65342 & 8.023\\
Second & Sum & .03012 & .65312 & 8.013\\
Second & Second & .03347 & .65377 & 8.021\\\bottomrule
\end{tabular*}
\vspace{-0.2cm}
\end{table}

\subsection{Which Matters More, Direction or Scale?}
We first vary direction and norm within each block. Taking the second visit's norm improves caption margin by .00419 with the joint direction and .00335 with the second direction (mean .00377, Holm-adjusted $p=.00027$). With this norm fixed, changing direction shifts the caption margin by just .00007 (Table~\ref{tab:directions}). The scale explains most of the caption gain. Yet Q4 error rises slightly with either direction. How does SPS lower it while retaining the caption gain?

\paragraph{One scale across blocks.}
Scaling each block separately preserves its local direction but can rotate the gradient formed by stacking all six blocks. SPS preserves that direction by keeping the relative strengths of the blocks intact. Pooling the six blocks improves caption margin by .00169 and lowers Q4 error by .187 over per-block scaling. Retaining only the second visit's contribution costs .206 on Q4. Its norm is most useful as a scale for the joint gradient across depth.

\begin{table*}[t]
\centering
\caption{Scaling the denoiser. Each model makes 16 calls per prediction. We report distinct blocks and denoiser parameters. Scheduled Loop uses stagewise constants fitted to the 954M SPS run. Higher is better on all six metrics.}
\label{tab:public-sps}
\studytable
\begin{tabularx}{\linewidth}{lrrr*{6}{R}}
\toprule
& \multicolumn{3}{c}{Architecture} & \multicolumn{3}{c}{VBench} & \multicolumn{3}{c}{VBench-I2V}\\
\cmidrule(lr){2-4}\cmidrule(lr){5-7}\cmidrule(lr){8-10}
Denoiser & Blocks & Width & Params (B) & Total & Quality & Semantic & Total & Quality & I2V Score\\
\midrule
Dense-Wide   & 16 & 2,048 & 1.508 & 73.7 & 77.1 & 60.2 & \textbf{82.5} & \textbf{76.5} & 88.4\\
Dense-Narrow & 16 & 1,600 & 0.954 & 71.9 & 75.6 & 57.0 & 79.8 & 72.5 & 87.1\\
\addlinespace[2pt]
Loop         & 10 & 2,048 & 0.954 & 72.6 & 76.2 & 58.2 & 80.7 & 73.6 & 87.7\\
Scheduled Loop & 10 & 2,048 & 0.954 & 73.9 & 77.3 & 60.5 & 81.6 & 74.4 & 88.8\\

\rowcolor{spsgray}
\textbf{Loop-SPS} & 10 & 2,048 & 0.954 & \textbf{74.8} & \textbf{78.0} & \textbf{61.8} & 82.1 & 74.9 & \textbf{89.3}\\
\bottomrule
\end{tabularx}
\end{table*}

\vspace{-0.1cm}
\paragraph{Specificity to the local gradient.}
Does local scaling help more when weights are shared? A fixed multiplier of .08 improves caption margin by .00501 for shared weights and .00249 for independent copies. The difference is .00252 $[.00067,.00435]$.

Matching the same norm by scaling the whole projection gradient costs .00468 in caption margin. Shuffling patches within frames before applying $M$ and then undoing the shuffle preserves rank but breaks spatial correspondence. At matched removal norm, the true grid gains .00392. Scaling the intended component matters even when the removed gradient has the same norm.
\vspace{-0.2cm}

\paragraph{Caption sensitivity.}
Replacing the caption with one matched for subject and activity raises T2V velocity MSE by .01214 for SPS and .01129 for Loop at $\sigma=.95$. The gap is already present at the first exit. In the per-block control, 98\% of the extra penalty is shared across frames, consistent with a change in sensitivity to scene content.

\section{Do Looping and SPS Still Help at 954M?}
\label{sec:scale}

\paragraph{Setup.}
We keep two passes over six blocks and widen them from 768 to 2,048 channels. Only the gradient rule differs across the three loops. All five models follow the same curriculum and generate 33-frame videos at $448\times256$ for VBench \citep{vbench} and VBench-I2V \citep{vbi}.

\paragraph{Results.}
At 954M, Loop retains 2,048 channels where Dense-Narrow fits 1,600. Loop leads by 0.7 points on VBench and 0.9 on VBench-I2V (Table~\ref{tab:public-sps}). At equal width, Dense-Wide leads Loop by 1.1 and 1.8. All four subscores follow this ordering. As at 134M, sharing pays off when the alternative is to narrow every block.

On the same architecture, SPS adds 2.2 and 1.4 points over Loop. Both gains exceed those of Loop over Dense-Narrow, bringing the total gains to 2.9 and 2.3 points.

A schedule fitted to the 954M SPS run gains 1.3 and 0.9 points over Loop. Adapting the scale to each batch adds 0.9 and 0.5 over that schedule. On VBench, quality gains less than semantics (0.7 vs.\ 1.3) but contributes more at four times the weight. Both I2V subscores rise by 0.5 even though SPS acts only on captioned T2V examples. The shared projections provide a path for transfer.

With 36.7\% fewer parameters, Loop-SPS overtakes Dense-Wide on three of four subscores and leads VBench by 1.1. On VBench-I2V, stronger image conditioning ($+0.9$) only partly offsets lower quality ($-1.6$), leaving a 0.4-point gap.

\section{Conclusion}
Sharing lets a video DiT retain wider blocks under a parameter budget. Denoising, caption alignment and image fidelity favor different visit orders. A second pass preserves appearance through frame-specific corrections and outperforms extra sampling steps on image fidelity at equal block cost. Sharing reverses the effect of shallow supervision. After joint training, the first visit dominates the local text gradient. These findings motivate SPS, which keeps the joint gradient direction and takes its norm from the second visit. At 954M parameters, SPS improves on Loop by 2.2 points on VBench and 1.4 on VBench-I2V.

\clearpage
\section*{Impact Statement}

Reusing weights reduces the storage needed to deploy a video generator. Wider access to video synthesis can benefit creative work and can also lower the cost of fabricating misleading footage. A video that preserves a reference image may still depict an event incorrectly. Our separate measurements of appearance and change are relevant to applications that use generated video to anticipate real events.

\section*{AI Disclosure Statement}
We used an AI assistant to polish the manuscript, it also helped select and arrange paired video examples. We checked the reported contrasts against the experiment tables, the diagrams against the model equations and the displayed frames against the saved evaluation outputs. 

\bibliography{study}
\bibliographystyle{icml2027}

\clearpage
\onecolumn
\appendix

\end{document}